\documentclass[a4paper,twoside]{article}
\usepackage{epsfig}
\usepackage{calc}
\usepackage{amssymb}
\usepackage{amstext}
\usepackage{amsmath}
\usepackage{amsthm}
\usepackage{multicol}
\usepackage{pslatex}
\usepackage{apalike}
\usepackage{algorithm2e}
\usepackage[bottom]{footmisc}
\usepackage{booktabs}
\usepackage{graphicx}
\usepackage{xcolor}
\usepackage{enumitem}
\usepackage{microtype}
\usepackage{array}
\usepackage{multirow}
\usepackage{url}
\usepackage{hyperref}
\usepackage{placeins}
\usepackage{SCITEPRESS}

\definecolor{navy}{HTML}{173552}
\definecolor{teal}{HTML}{168C84}
\definecolor{softgray}{HTML}{F2F5F8}
\newcommand{\benchmark}{\mbox{\textsc{EvidenceRevision}}\allowbreak\mbox{\textsc{Bench}}}
\newcommand{\ledger}{\textsc{Canonical Evidence Ledger}}
\newcommand{\pct}[1]{#1\%}

\newif\ifanonsubmission
\ifdefined\ICAARTANON
  \anonsubmissiontrue
\else
  \anonsubmissionfalse
\fi
\ifanonsubmission
  \hypersetup{pdfauthor={Anonymous authors}}
\else
  \hypersetup{pdfauthor={Siru Tao, Xin Xu, Qingze Wang}}
\fi
\hypersetup{
  colorlinks=true,
  linkcolor=navy,
  citecolor=navy,
  urlcolor=teal,
  pdftitle={An Executable Benchmark for Faithful Evidence Revision in LLM-Based Scientific Synthesis}
}
\setlist{nosep,leftmargin=*}
\title{An Executable Benchmark for Faithful Evidence Revision in LLM-Based Scientific Synthesis}

\ifanonsubmission
  \author{\authorname{Anonymous Authors}}
\else
  \author{\authorname{Siru Tao\sup{1}, Xin Xu\sup{1} and Qingze Wang\sup{2}}
  \affiliation{\sup{1}Carnegie Mellon University, Pittsburgh, USA}
  \affiliation{\sup{2}Georgia Institute of Technology, Atlanta, USA}}
\fi

\abstract{When scientific evidence changes, which parts of a synthesis should change,
and which should remain fixed? We introduce \benchmark{}, an executable benchmark
whose evaluation unit is an operation-conditioned revision contract: absolute numerical
targets, required transitions, and agreement across histories with identical terminal
evidence. Seven evidence operations generate five-world cases that couple preservation,
material revision, and correct reconciliation. The benchmark also tests its own score
coverage through deterministic response controls. Under the frozen tolerances, an
unchanged prior state can pass faithful endpoint scoring, while a correctly directed
update can retain an incorrect absolute count; the contract exposes both failures.
We evaluate four model families on a frozen 48-case operation grid and three renderings
of a matched 16-case subset. Material updates preserve the gold conclusion label in
36/48 cases. Claude Sonnet 4.6 achieves \pct{81.3} late-update decision accuracy but
\pct{47.9} joint endpoint accuracy. Under full-context recomputation, Gemini 2.5
Flash-Lite produces agreeing pairs on 39/48 cases, yet only 1/48 pairs are faithful.
GPT-5.4 reaches 47/48 across the four main endpoint conditions; Claude's pre-specified
endpoint-order test is not significant ($p=.125$). These results support evaluating
revision as a relation between evidence states, rather than as an isolated final
answer. Deterministic generation, matched-history protocols, local scoring, and
executable score controls make the design reusable.}

\begin{document}
\onecolumn \maketitle \normalsize \setcounter{footnote}{0} \vfill

\section{\uppercase{Introduction}}

An evidence update is not simply a new question with a new answer. It imposes a
structured obligation on an existing synthesis: some quantities must change, others
must remain fixed, and different routes to the same evidence should reconcile.
For example, excluding an ineligible study can change the independent-study count
and pooled effect without changing a ``support'' conclusion. Re-encoding a confidence
interval as a standard error changes the report but should leave the synthesis intact.
An evaluation that scores only the final answer loses this distinction between
\emph{responding to an update} and \emph{already being close to its result}.

Existing benchmarks evaluate research reports, citations, study selection, and
clinical evidence synthesis \cite{du2025deepresearch,xie2026metasyn,shafqat2026ksr,gumus2026evidenceagentbench}.
Revision benchmarks and dependency-aware memory methods evaluate how agents respond
to feedback or invalidated information \cite{chen2026mrdre,chao2026stale,wang2026stategraph,retinraj2026context}.
\benchmark{} makes the update itself the unit of evaluation in post-retrieval
scientific synthesis. Its central design is an \emph{operation-conditioned revision
contract}: an interpretable evidence operation determines both an absolute target and
the relations that must hold between successive outputs. A second, oracle-preserving
operation creates alternative histories with a common terminal input. The resulting
case tests numerical correctness, responsiveness, and cross-history agreement together.

\benchmark{} instantiates this task with fictional scientific reports and executable
random-effects synthesis. Each item starts from an evidence world $W$ and two
operations $T_A,T_B$, such as disclosing shared participants, excluding a study,
adding a secondary publication, or changing a confidence interval to a standard
error. The oracle admits only cases satisfying
\begin{equation}
 O(T_B(T_A(W)))=O(T_A(T_B(W))). \label{eq:commute-intro}
\end{equation}
This construction turns semantic equivalence into an experimental control. Stateful
calls receive the same final documents in the same order with the same instructions;
only the prior working synthesis differs. Each case therefore couples three
obligations: \emph{preserve} unaffected quantities, \emph{revise} affected quantities,
and \emph{reconcile} alternative histories at a correct endpoint.

The benchmark tests its scoring design as well as model behavior. Deterministic
response controls demonstrate which checks detect a frozen prior, a systematic count
offset, or divergent but individually acceptable endpoints. Stored model outputs then
show the practical value of separating these questions: Claude passes 39/48 late-update
decisions but only 23/48 joint numerical endpoints; Gemini's recomputed outputs agree
on 39/48 pairs but are faithful on only 1/48. Alongside GPT's near-ceiling endpoints,
these profiles distinguish synthesis accuracy, transition responsiveness, and
cross-history consistency instead of compressing them into one success rate.

Our contributions are:
\begin{itemize}
  \item \textbf{Operation-conditioned revision contracts.} Seven scientific operations
  and executable oracles connect absolute targets to required transitions. Matched
  terminal inputs make distinct histories comparable within each five-world case.
  \item \textbf{Executable validation of score coverage.} Deterministic positive and
  negative controls establish the distinct roles of transition, endpoint, and pair
  checks under the frozen scoring rules. Model-level decompositions expose failures
  hidden by conclusion labels or agreement alone.
  \item \textbf{A reusable benchmark and diagnostic study.} A frozen $2\times4$ grid,
  four-model baselines, and matched renderers accompany generators, validators,
  prompt export, local scoring, and extraction-and-execution references.
\end{itemize}

\begin{figure*}[t]
  \centering
  \includegraphics[width=0.98\textwidth]{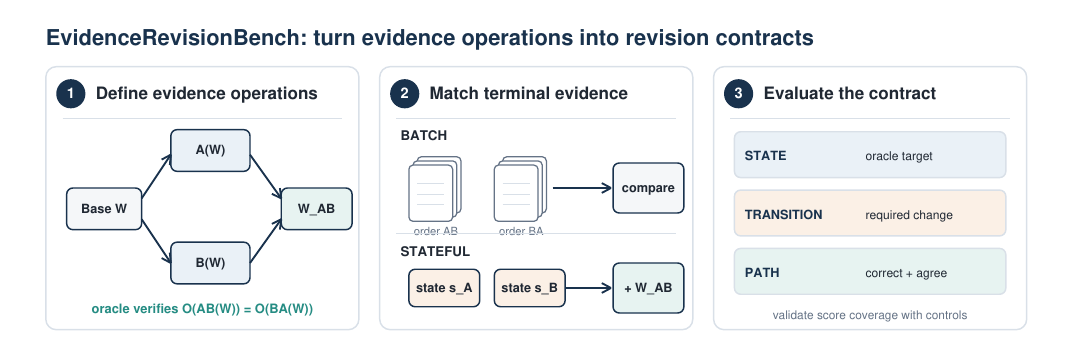}
  \caption{\textbf{An operation-conditioned revision contract.}
  Scientific operations generate oracle targets and transition relations. Matched
  protocols hold terminal evidence fixed; state, transition, and path checks jointly
  test preservation, material revision, and correct reconciliation.}
  \label{fig:architecture}
\end{figure*}

\section{\uppercase{Related Work and Positioning}}

\paragraph{Behavioral and metamorphic evaluation.}
CheckList separates minimum functionality, invariance, and directional-expectation
tests \cite{ribeiro2020checklist}. \benchmark{} builds on this behavioral-testing
principle with numerical revision contracts: scientific operations determine expected
relations, executable oracles supply absolute targets, and matched histories connect
transition tests to paired correctness. Deterministic response controls additionally
check the error coverage of the resulting scores.

\paragraph{Order, revision, and memory.}
Prior work studies source-order sensitivity in summarization \cite{deyoung2024synthesize}
and architectural order-independence \cite{mcilroyyoung2024order}. Belief-R and
BayesBench evaluate revision against changing premises or Bayesian belief trajectories
\cite{wilie2024belief,samanta2026bayesbench}. MemoryAgentBench covers incremental
memory capabilities \cite{hu2025memoryagentbench}; related studies address stale
state, revocation, consolidation, and experience order
\cite{chao2026stale,patel2026supersede,zhou2026tepa,sun2026memory,zhang2026memories,yang2026path}.
\benchmark{} connects revision to numerical evidence contracts under fixed terminal
inputs. Operational certificates for physical representations also use oracle-gated
$AB/BA$ tests \cite{tan2026physical}; here scientifically commuting endpoints supply
a common target for comparing working-state histories.

\paragraph{Deep-research revision and evidence synthesis.}
DeepResearch Bench evaluates reports and citations \cite{du2025deepresearch}.
MetaSyn uses expert-curated meta-analyses \cite{xie2026metasyn}, while KSR decomposes
screening, extraction, analysis, and synthesis \cite{shafqat2026ksr}. Relational
binding and numeric attribution remain difficult in multi-document meta-analysis
\cite{tan2026structural}. Mr Dre tests multi-turn report revision and retention under
changing feedback \cite{chen2026mrdre}. Our design instead fixes terminal evidence
and tests whether different histories reach the same correct numerical state.
Controlled worlds make provenance and counterfactual transitions executable.
Certificate-gated interventions likewise use recoverability as a prerequisite for
representation tests \cite{tan2026latentworld}; our oracle establishes the common
target before history variation is scored.

\paragraph{Structured state and recomputation.}
TEPA assigns lifecycle validity to revocable precedents \cite{zhou2026tepa}, and
LedgerMind represents multimodal tool evidence in a provenance-constrained ledger
\cite{du2026ledgermind}. Chu compares memory repair with full and source-filtered
re-reading under revocation and replacement in clinical records \cite{chu2026evidence}.
These approaches motivate reference configurations for our task. Full-context
recomputation removes the prior synthesis; the \ledger{} extracts cohort roots,
admissibility, harmonized effects, and uncertainty, then executes statistical pooling.

\paragraph{Recent validity and dependency benchmarks.}
Concord and StaleBench evaluate stale context and retrieval
\cite{liu2026concord,murshed2026stalebench}. StateGraph tests dependency-aware revision
\cite{wang2026stategraph}; Dependency-Aware Context Graphs evaluates workflow repair
against executable references \cite{retinraj2026context}. Impact Is Not Invalidation
tests execution-verified claim changes in repositories \cite{anand2026impact}.
EvidenceAgentBench evaluates clinical evidence synthesis from real Cochrane reviews
\cite{gumus2026evidenceagentbench}. These resources locate our contribution at the
intersection of executable update relations and controlled scientific aggregation
(Table~\ref{tab:positioning}).

\begin{table*}[t]
\centering
\small
\caption{Evaluation targets and the design of \benchmark{}.}
\label{tab:positioning}
\begin{tabular}{>{\raggedright\arraybackslash}p{0.21\textwidth}
  >{\raggedright\arraybackslash}p{0.34\textwidth}
  >{\raggedright\arraybackslash}p{0.39\textwidth}}
\toprule
Resource & Evaluation target & Distinction from the present task \\
\midrule
CheckList \cite{ribeiro2020checklist} & Behavioral invariance and directional tests & Our operations have numerical synthesis semantics and matched terminal histories. \\
Mr Dre \cite{chen2026mrdre} & Feedback-driven report revision & Report-level retention and revision, rather than exact numerical synthesis transitions. \\
MetaSyn / EvidenceAgentBench \cite{xie2026metasyn,gumus2026evidenceagentbench} & Scientific study selection and evidence synthesis & Real-literature evaluation; we use constructed updates to establish exact paired targets. \\
BayesBench \cite{samanta2026bayesbench} & Belief trajectories under accumulating evidence & Bayesian belief targets, rather than report-to-cohort resolution and statistical pooling. \\
Concord / StaleBench \cite{liu2026concord,murshed2026stalebench} & Context coherence and stale retrieval & Source freshness and retrieval; our evidence package is already supplied. \\
StateGraph / Context Graphs \cite{wang2026stategraph,retinraj2026context} & Dependency-aware state and workflow repair & Selective revision of dependent states; we test controlled scientific aggregation. \\
When Evidence Changes \cite{chu2026evidence} & Memory repair versus re-reading clinical records & Our target is scientific aggregation under matched-terminal update paths. \\
Impact Is Not Invalidation \cite{anand2026impact} & Execution-verified claim invalidation & Repository changes and executable claims, rather than scientific evidence operations. \\
\benchmark{} & Operation-conditioned scientific revision & Numerical targets and transition relations, matched terminal histories, and executable score-coverage controls. \\
\bottomrule
\end{tabular}
\end{table*}

\section{\uppercase{Formal Task}}

An evidence world $W$ contains reports $r_i$ linked to latent study roots $z_i$.
Each report stores an effect $e_i$, standard error $s_i$ (or an equivalent interval),
sample size, design eligibility, publication status, and report-to-root relation.
The oracle filters invalid reports, collapses multiple publications sharing a root,
and computes a DerSimonian--Laird random-effects synthesis
\cite{dersimonian1986meta}:
\begin{equation}
  O(W)=(d,\mu,\ell,u,k,\tau^2,I^2),
\end{equation}
where $d$ is the decision, $\mu$ and $[\ell,u]$ are the pooled standardized mean
difference and 95\% interval, $k$ is the independent-study count, and
$\tau^2,I^2$ quantify heterogeneity \cite{higgins2002heterogeneity}.

A narrative-state agent updates $s_t$ via
\begin{equation}
  s_{t+1}=U(s_t,R(W_{t+1})),\qquad y_{t+1}=G(s_{t+1}),
\end{equation}
where $R$ renders the current evidence package. Even when Equation
\ref{eq:commute-intro} holds for the world, the learned update operator $U$ need not
commute. The benchmark therefore observes both the final answer and the transition
induced by every edge of the square.

An \emph{operation-conditioned revision contract} specifies what a valid revision
must satisfy at three levels. At each state $v$, an oracle check $C_v(y_v)$ tests
the answer against $O(W_v)$. On each edge $e=(v,v')$, a relation $\rho_e$ derived
from the two oracle states defines an update-law check $L_e(y_v,y_{v'})$.
At the common terminal evidence, a pair check $I(y_{AB},y_{BA})$ tests agreement.
The relations specify case-dependent preservation or change of the decision,
effect, and independent-study count. Thus a material operation may preserve one
quantity while changing another. Section~\ref{sec:metrics} gives the frozen score
definitions. Reporting the checks separately retains their diagnostic resolution.

\section{\uppercase{EvidenceRevisionBench: Design and Release}}

\subsection{From Evidence Operations to Revision Contracts}

The generator couples \emph{preservation}, \emph{revision}, and \emph{reconciliation}
around one evidence world. A preservation operation changes the reports while keeping
the oracle fixed. A material operation induces case-specific changes in the decision,
effect, or count. Applying both in either order produces histories that must reconcile
at the same scientific result. The frozen grid crosses two preservation operators with
four material-update classes, making the same case a control for irrelevant change
and a test of required change. Unlike an isolated input--answer pair, the case retains
the expected relationships among intermediate and terminal states.

Release validation requires a closed evidence package, a deterministic gold state,
interpretable operations, oracle-equivalent endpoints, and prompts that hide latent
root identifiers and intervention labels. Commutation is checked for each generated
case; it is not assumed for arbitrary scientific updates. Rendered worlds are fictional.

\begin{figure*}[t]
  \centering
  \includegraphics[width=0.98\textwidth]{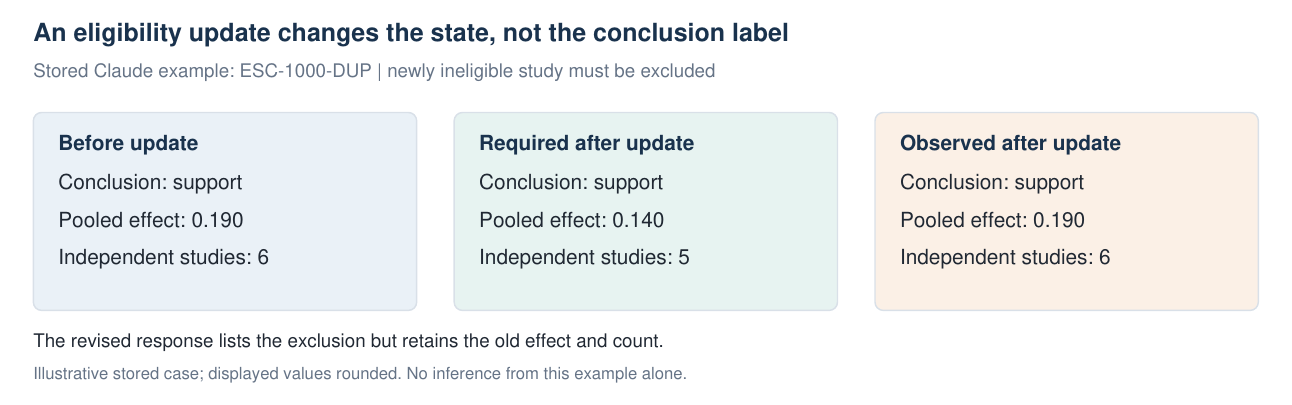}
  \caption{\textbf{A correct label can conceal a stale state.} In stored case
  ESC-1000-DUP, an eligibility update leaves the gold conclusion at ``support''
  but changes the effect and independent-study count. Claude's prior synthesis is
  endpoint-correct; its revised output repeats the old numerical state despite
  listing the newly ineligible report among exclusions. Values are rounded for display.}
  \label{fig:anatomy}
\end{figure*}

\subsection{Data Model and Case Generation}

The public unit is a five-world commuting square:
\begin{equation}
 \mathcal{C}=\{W,W_A,W_B,W_{AB},W_{BA},E\},
\end{equation}
where $E$ contains executable summaries and expected relations for six directed
edges. Worlds serialize to JSONL and contain only typed reports and protocol metadata;
prompts are rendered at evaluation time. Separating semantic data from presentation
allows the same case to be audited structurally, displayed as concise evidence cards,
or rendered as paper-like prose.

Generation proceeds in four stages. First, a seeded base world is initialized with six
target trials. Operation-specific templates set their effects and standard errors.
Second, nuisance reports are added: disclosed secondary publications,
an ineligible observational study, and a retracted registry analysis. Third, the two
operations are independently applied and the $A$, $B$, $AB$, and $BA$ worlds are
created. Finally, the oracle recomputes every world and rejects the case unless both
final routes match to numerical tolerance. The report order is separately randomized
for batch evaluation. Released cases contain 15--16 visible reports, enough to require
lineage tracking while remaining auditable. The 48 document realizations span
20 distinct operation-specific trajectories. We group cases within each operation
pair by the oracle decision, effect, interval bounds, independent count, $\tau^2$
and $I^2$ across all five worlds, rounding numerical values to 12 decimal places.

\subsection{Executable Controls for Score Coverage}
\label{sec:complementary}

A conclusion label is a many-to-one summary of the numerical evidence. On the frozen
grid, admissibility, dependence, and precision updates preserve the label in all
36 cases, while heterogeneity changes it in 12 cases
(Table~\ref{tab:design-coverage}). Label stability therefore cannot determine whether
an update was irrelevant or whether the underlying synthesis needs revision.

To test the contract's error coverage, we construct four response controls from the
frozen oracle states and run them through the unchanged scorer
(Table~\ref{tab:contract-controls}). \emph{Exact revision} is the positive control.
\emph{Frozen prior} copies the oracle at $W_A$ to both terminal outputs: it passes
faithful endpoint scoring on all 12 precision cases, yet fails every material-update
law. Endpoint closeness therefore does not certify that the required update occurred.

\emph{Count offset} adds one to every oracle study count before and after revision.
All update directions and terminal agreements remain correct, but no endpoint passes
the absolute count check. \emph{Split endpoints} places the two terminal effects at
$\mu-.02$ and $\mu+.02$: both are within the frozen .025 oracle tolerance, but their
.04 difference fails pair agreement. This last distinction arises from finite scoring
tolerances; exact equality to a common oracle would already imply agreement.

These controls make the scoring design inspectable: transition laws detect a missed
revision, absolute targets detect a shared offset, and pair checks detect disagreement
within the endpoint acceptance band. They also explain why faithful \emph{endpoint}
scoring must be reported alongside update laws when evaluating revision.

\begin{table}[t]
\centering\small
\caption{\textbf{Scoring the scorer.} Deterministic controls on all 48 frozen cases,
not model outputs. $L_B$: material-update law; Both $C$: both endpoints correct;
$I$: pair agreement; $F$: both correct and agreeing. Split endpoints specify no
prior state, so their transition check is not applicable.}
\label{tab:contract-controls}
\resizebox{\columnwidth}{!}{
\begin{tabular}{lrrrr}
\toprule
Control & $L_B$ & Both $C$ & $I$ & $F$ \\
\midrule
Exact revision & 48 & 48 & 48 & 48 \\
Frozen prior & 0 & 12 & 48 & 12 \\
Count offset & 48 & 0 & 48 & 0 \\
Split endpoints & -- & 48 & 0 & 0 \\
\bottomrule
\end{tabular}
}
\end{table}

\begin{table*}[t]
\centering\small
\caption{\textbf{What the frozen design tests.} Counts over the material update $B$,
grouped across the two preservation operators. ``Copy'' sends the exact pre-update
oracle response to the post-update scorer without revising it: this is a deterministic
metric probe, not a model baseline. Endpoint scoring uses the original tolerances;
update laws check the required transition. Exact oracle revision passes all 48 laws.}
\label{tab:design-coverage}
\resizebox{\textwidth}{!}{
\begin{tabular}{lrrrrr}
\toprule
Material update & $N$ & Label stable & Count changes & Copy: endpoint & Copy: update law \\
\midrule
Admissibility & 12 & 12 & 12 & 0 & 0 \\
Dependence & 12 & 12 & 12 & 0 & 0 \\
Precision & 12 & 12 & 0 & 12 & 0 \\
Heterogeneity & 12 & 0 & 0 & 0 & 0 \\
\bottomrule
\end{tabular}
}
\end{table*}

\subsection{Evidence Operations}

The seven operations cover three recurring evidence-management problems: provenance
(duplicate publication and dependence disclosure), admissibility (eligibility and
retraction), and statistical interpretation (precision, heterogeneity, and equivalent
representation). Table~\ref{tab:operations} states their executable laws. The frozen
confirmatory grid crosses two oracle-preserving transformations (duplicate and
representation) with four material-update classes. Its admissibility cells use
eligibility under duplicate and retraction under representation; the other six cells
cross both preserving operations with dependence, precision, and heterogeneity.

\begin{table}[t]
\centering
\small
\caption{Atomic operations and executable evidence laws.}
\label{tab:operations}
\resizebox{\columnwidth}{!}{\begin{tabular}{>{\raggedright\arraybackslash}p{0.27\columnwidth}
  >{\raggedright\arraybackslash}p{0.65\columnwidth}}
\toprule
Operation & Required oracle behavior \\
\midrule
Duplicate & A secondary publication does not increase independent evidence. \\
Represen-\newline tation & Equivalent CI and SE encodings preserve all synthesis statistics. \\
Precision & Improved precision changes inverse-variance weighting. \\
Heterogeneity & Increased disagreement updates uncertainty and $I^2$. \\
Dependence & Shared cohorts collapse before pooling and reduce $k$. \\
Eligibility /\newline retraction & Invalid evidence is excluded and the synthesis recomputed. \\
\bottomrule
\end{tabular}}
\end{table}

The original batch benchmark contains four combinations: dependence$\times$retraction,
precision$\times$heterogeneity, duplicate$\times$eligibility, and
representation$\times$retraction. The initial stateful study selected the last two
families using a four-case development gate. The new confirmatory grid retains those
two cells as direct replications and adds six cells that vary the scientific mechanism
requiring revision. In every cell, one operation preserves the oracle and the other
requires a material update, making late-versus-early revision interpretable.

\subsection{Benchmark Tracks}

\begin{table}[t]
\centering
\small
\caption{Benchmark tracks and experimental roles. ``Discovery'' and ``confirmatory''
are disjoint; the eight-case operation-grid pilot is excluded from all estimates.}
\label{tab:tracks}
\resizebox{\columnwidth}{!}{\begin{tabular}{>{\raggedright\arraybackslash}p{0.28\columnwidth}
  >{\raggedright\arraybackslash}p{0.14\columnwidth}
  >{\raggedright\arraybackslash}p{0.20\columnwidth}
  >{\raggedright\arraybackslash}p{0.28\columnwidth}}
\toprule
Track & Cases & Unit & Controlled contrast \\
\midrule
Atomic capability & Gen. & Pair & One evidence law \\
Batch-order baseline & 40 & $AB,BA$ & Fresh-call order sensitivity \\
Stateful discovery & 18 & Full square & Two original operation cells \\
Grid confirmation & 48 & Full square & Eight cells; three configurations \\
Renderer robustness & 16 & Full square & Same cases; three renderers \\
Extraction reference & 48 & Final world & Narrative state vs typed execution \\
\bottomrule
\end{tabular}}
\end{table}

\paragraph{Atomic track.}
Paired worlds isolate one operation. This track is useful for capability diagnosis and
for validating a new renderer or model integration before the more expensive square.

\paragraph{Batch-order track.}
For each of 40 cases (10 per composition), $AB$ and $BA$ contain the same final report
multiset and gold target but use independently randomized report order. Calls start
from fresh context. This tests terminal invariance without persistent agent state.

\paragraph{Stateful-history tracks.}
Each case branches one base synthesis through intermediate $A$ and $B$ states. The final
call receives the previous structured synthesis plus the complete terminal package.
Thus final documents, document order, instructions, and gold are identical; only the
immediately preceding working state differs. The 18-case discovery set and 48-case
grid confirmation are disjoint. Two fresh-context canonical recomputations provide a
reference condition under the same evidence, but with different prompt framing.

\paragraph{Renderer-robustness track.}
The frozen subset contains two confirmatory cases from every operation cell. Each is
presented as a compact forensic record, a structured evidence card, and paper-like
prose. Case identifiers, oracle states, operation order, and scorer remain fixed. This
track tests whether a configuration difference depends on a single presentation.

\paragraph{Extraction-and-execution reference track.}
The 48 confirmatory final packages are compiled into report-level ledgers. The language model
extracts typed fields, while deterministic code performs filtering, root collapse, and
pooling. Each extraction starts fresh from the final package; no ledger is maintained
across earlier updates.

\subsection{Metrics and Diagnostics}
\label{sec:metrics}

For a response $y$, endpoint correctness is
\begin{equation}
C(y)=\mathbb{1}[\hat d=d]\,
\mathbb{1}[|\hat\mu-\mu|\leq .025]\,
\mathbb{1}[|\hat k-k|\leq .1]. \label{eq:endpoint}
\end{equation}
The response must also have a valid decision and finite effect, interval bounds,
and study count. Interval accuracy and optional confidence are not components of $C$.
Pairwise invariance $I(y_{AB},y_{BA})$ requires equal decisions and the same effect and
count tolerances between outputs. The faithful pair score is
\begin{equation}
F=C(y_{AB})C(y_{BA})I(y_{AB},y_{BA}),
\end{equation}
so two consistent but wrong answers cannot pass. We also report decision-only match,
effect and count error, CI-width agreement, and edge-wise update-law accuracy. A
\emph{stale copy} is flagged when an operation requires a material effect, count, or
decision change, yet the final response preserves the prior decision and count and
moves the effect by at most .001.

Material-update diagnostics compare $B$ on $W\!\rightarrow W_B$ (early) with
$W_A\!\rightarrow W_{AB}$ (late). Preserving $A$ edges are scored separately.
This same-operation routing follows a post-hoc audit documented in
Appendix~\ref{sec:audit}. Missing or invalid transitions fail update-law and
stale-free success, but are not labeled observed stale copies.

\paragraph{Descriptive state diagnostics.}
An additional offline analysis separates a correct decision with an incorrect
joint endpoint (a \emph{masked state error}) from errors in effect and count.
Interval error is reported separately as
the mean absolute error of the two interval bounds, with no new success threshold.
For material $B$, a four-cell transition table records correct-to-correct,
correct-to-wrong, wrong-to-correct, and wrong-to-wrong outcomes against the oracle
at each edge's own source and destination. Prior-correct subsets differ between
edges and models, so their conditional rates are descriptive, not matched causal
estimates of update timing. A second decomposition partitions each output pair by
agreement and whether both endpoints are correct. Its four cells are faithful,
agreeing but incorrect on at least one endpoint, disagreeing despite two correct
endpoints, and disagreeing with at least one incorrect endpoint. The two-correct
disagreement cell is possible because two values can each fall within .025 of the
oracle yet differ from one another by more than .025.

\subsection{Using and Extending the Benchmark}

The accompanying repository is installable with Python 3.10 or newer and requires no
API key for generation, validation, prompt export, or scoring. The core workflow is:
\begin{flushleft}
\texttt{pip install -e .}\\
\texttt{evidence-revision-bench benchmark-info}\\
\resizebox{\columnwidth}{!}{\texttt{evidence-revision-bench validate-composition path.jsonl}}\\
\resizebox{\columnwidth}{!}{\texttt{evidence-revision-bench export-composition-prompts path.jsonl}}\\
\resizebox{\columnwidth}{!}{\texttt{evidence-revision-bench score-composition path.jsonl run.jsonl}}
\end{flushleft}
Submissions are JSONL rows containing \texttt{case\_id}, \texttt{world\_label}, and a
\texttt{response} object. That object contains the categorical conclusion, effect,
interval, and independent-study count. Scoring is local and never invokes an LLM judge.
The repository documents the submission contract and includes automated tests,
frozen benchmark files, and command-line help. Appendix~\ref{sec:submission} gives an example response.

The response controls in Table~\ref{tab:contract-controls} run locally with
\texttt{python scripts/audit\_revision\_contracts.py}. They provide a regression
check for the evaluation contract when implementing a scorer or extending a task:
exact revision should pass, and each controlled error should be detected by its
designated check. The script also verifies identical terminal inputs under all
three renderers. Extensions with different tolerances should define corresponding
control magnitudes rather than reuse the numerical offsets unchanged.

New domains register deterministic callables through \texttt{EvidenceOperation}, build
both orders with \texttt{build\_commuting\_square}, and call
\texttt{require\_commuting\_square} before release. A valid extension must document the
operation semantics, renderer, hidden oracle fields, tolerance, and intended update
law. Private generation seeds can be used for held-out evaluation without changing the
public scoring contract.

\section{\uppercase{Experimental Protocol}}

\subsection{Models and Execution}

We evaluate GPT-5.4, Claude Sonnet 4.6, DeepSeek V4 Flash (2026-04-23), and Gemini
2.5 Flash-Lite through one API gateway, using temperature zero where supported. Each
model receives the same closed evidence package and synthesis protocol within each
condition. Narrative and recompute outputs use the same synthesis schema; the ledger
uses a different extraction prompt and record schema. Malformed or truncated outputs
are retried with the identical prompt; no case
is removed because of model performance. The executable scorer, rather than an LLM
judge, determines every endpoint. Append-only logs are resolved by the latest attempt,
not the latest successful attempt. Missing or invalid outputs fail the affected metrics
without reducing the scheduled denominator; coverage is reported separately.

\subsection{Frozen Splits and System Configurations}

The initial 18-case study is retained as a discovery result. A separate replication
protocol was frozen before model calls on the new data. Its development split contains
one case per operation cell ($N=8$) and is excluded from every estimate. The held-out
confirmatory split contains six new cases per cell ($N=48$), with 16 terminal decisions
each for support, refute, and insufficient evidence. The two original operation cells
are represented, but no discovery case is reused.

We compare three system configurations. \emph{Narrative Carryover} passes the prior
synthesis as mutable state; material $B$ occurs second on the $A\!\rightarrow AB$
route or first on the $B\!\rightarrow BA$ route. \emph{Full-context Recompute} receives the same
complete terminal package without a prior narrative. \emph{Canonical Evidence Ledger}
uses the model only to compile typed report records, after which deterministic code
filters, collapses roots, harmonizes directions, and pools effects. A pre-specified
16-case subset (two cases per cell) is additionally rendered as evidence cards and
paper-like reports; together with the original forensic rendering, this gives three
matched presentation styles.

\subsection{Hypotheses and Inference}

The confirmatory primary hypothesis compares Claude's endpoint correctness under late
versus early material updates over all 48 cases. Binary paired outcomes use two-sided
exact McNemar tests. We report paired risk differences with deterministic 100,000-draw
case-paired bootstrap intervals. The five secondary contrasts (matched-$B$ update law,
matched-$B$ stale-free update, full-context recompute, ledger, and decision-only scoring)
form one revised exploratory Holm-corrected family following the edge-routing audit.
The primary endpoint, cases, and tolerances are unchanged; Appendix~\ref{sec:audit}
records the correction and the status of the original local protocol.

Renderer robustness uses the frozen secondary subset. Within each renderer, we
compare faithful Narrative Carryover and Full-context Recompute by exact McNemar test
and correct the three renderer tests with Holm's procedure. The aggregate renderer
effect treats the case, not an individual rendering, as the independent unit: confidence
intervals use a case-cluster bootstrap, and the two-sided $p$ value enumerates all
$2^{16}$ case-level sign flips. The 18-case discovery and 48-case confirmation are
reported separately; their 66-case combination appears only as a descriptive
sensitivity analysis.

The December 2026 reanalysis adds component errors, prior-state transitions, and
paired-outcome decompositions from stored outputs, together with deterministic
score probes on frozen cases. These are post-hoc descriptive analyses with no new
hypothesis tests or changes to the original inferential families.

\section{\uppercase{Results}}

\begin{figure*}[t]
  \centering
  \includegraphics[width=0.98\textwidth]{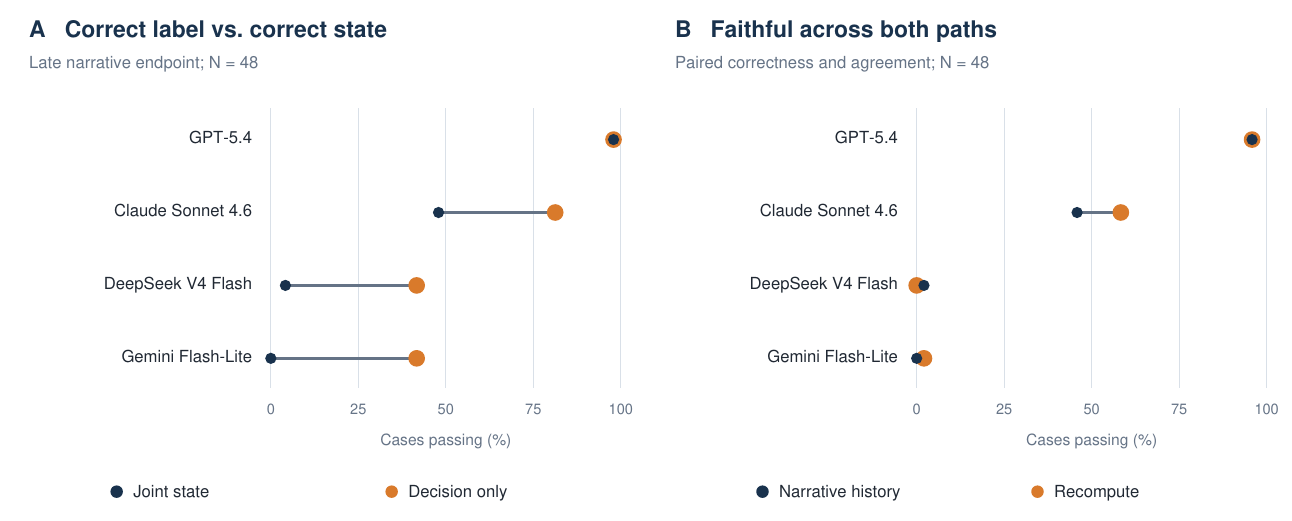}
  \caption{\textbf{Evaluation granularity and paired fidelity on the frozen grid.}
  (A) Decision-only and joint endpoint accuracy for late narrative updates. The
  difference counts correct labels that conceal incorrect effect or study-count
  fields. (B) Faithful-pair accuracy requires two correct and mutually consistent
  outputs. All rates are descriptive point estimates over 48 cases per model.}
  \label{fig:confirmatory}
\end{figure*}

\begin{table*}[t]
\centering
\small
\caption{Evidence-state evaluation on the frozen grid (counts out of 48).
Decision, joint, and masked columns use the late narrative endpoint; masked means
decision-correct but joint-incorrect. Faithful columns score both routes jointly.
Recompute joint uses canonical $AB$; ledger uses fresh extraction plus deterministic
pooling. All scheduled final responses are valid.}
\label{tab:main-confirmatory}
\resizebox{\textwidth}{!}{
\begin{tabular}{lrrrrrrr}
\toprule
Model & Decision & Joint & Masked & History faithful & Recompute joint & Recompute faithful & Ledger joint \\
\midrule
GPT-5.4 & 47 & 47 & 0 & 46 & 47 & 46 & 47 \\
Claude Sonnet 4.6 & 39 & 23 & 16 & 22 & 33 & 28 & 48 \\
DeepSeek V4 Flash & 20 & 2 & 18 & 1 & 0 & 0 & 33 \\
Gemini 2.5 Flash-Lite & 20 & 0 & 20 & 0 & 1 & 1 & 23 \\
\bottomrule
\end{tabular}
}
\end{table*}

\begin{table*}[t]
\centering
\small
\caption{Claude primary test and audited secondary inference. Positive risk differences favor the right-hand
condition. The primary endpoint is shown without multiplicity adjustment; the other
five comparisons form one revised exploratory Holm family. Confidence intervals are
pointwise. Stale-free success requires a valid response, not just absence of a flag.}
\label{tab:claude-inference}
\resizebox{\textwidth}{!}{\begin{tabular}{lrrrrrr}
\toprule
Paired comparison & Left correct & Right correct & Risk difference & Bootstrap 95\% CI & Exact $p$ & Holm $p$ \\
\midrule
Late vs. early endpoint (primary) & 23/48 & 28/48 & +10.4 & [0.0, 20.8] & .125 & -- \\
Matched $B$-law: late vs. early & 21/48 & 24/48 & +6.3 & [$-$6.3, 18.8] & .5078 & .5078 \\
Matched stale-free $B$: late vs. early & 25/48 & 33/48 & +16.7 & [6.3, 27.1] & .00781 & .02344 \\
Late vs. full-context endpoint & 23/48 & 33/48 & +20.8 & [4.2, 37.5] & .0414 & .0828 \\
Late vs. executable-ledger endpoint & 23/48 & 48/48 & +52.1 & [37.5, 66.7] & $5.96\!\times\!10^{-8}$ & $2.98\!\times\!10^{-7}$ \\
Joint endpoint vs. decision only & 23/48 & 39/48 & +33.3 & [20.8, 47.9] & $3.05\!\times\!10^{-5}$ & .000122 \\
\bottomrule
\end{tabular}}
\end{table*}

\subsection{Correct Labels Can Conceal Incorrect States}

Table~\ref{tab:main-confirmatory} separates three questions: whether the label is
correct, whether the joint numerical endpoint is correct, and whether both paths
are faithful. Under late narrative updates, Claude passes 39/48 decisions but
23/48 joint endpoints; DeepSeek passes 20/48 and 2/48; Gemini passes 20/48 and
0/48. GPT passes 47/48 under both metrics. The corresponding masked-error counts
are 16, 18, 20, and 0. These nested criteria expose errors hidden by a correct label.

The component breakdown locates the affected fields
(Appendix~\ref{sec:descriptive}). Claude's late outputs include one effect-only
numeric failure, nine count-only failures, and eight failures of both quantities;
other endpoint failures concern the decision. DeepSeek and Gemini frequently
fail both numeric fields. CI-bound errors are reported separately because interval
accuracy was not part of the frozen joint endpoint.

\subsection{Agreement Can Conceal an Incorrect State}

Output agreement measures stability, not truth. Table~\ref{tab:paired-outcomes}
decomposes all 48 pairs in each configuration under the existing tolerances.
For Claude with narrative carryover, 37 pairs agree but only 22 are faithful:
15 agreeing pairs have at least one incorrect endpoint. DeepSeek has 27 agreeing
pairs and one faithful pair. Gemini illustrates the distinction most sharply under
recomputation: 39 pairs agree, but 38 of these fail oracle correctness, leaving
one faithful pair. By contrast, all 46 agreeing GPT history pairs are faithful.

These profiles give paired correctness a concrete role in the benchmark design.
Agreement alone would assign high scores to some configurations that repeatedly
produce an incorrect state. The partition identifies how much observed agreement
actually reaches a correct synthesis.

\begin{table*}[t]
\centering\small
\caption{\textbf{Agreement versus faithful endpoints} (counts out of 48).
``Agree'' is the sum of ``Faithful'' and ``Agree, fail.'' The last four columns
partition every pair: pass means both endpoints satisfy oracle correctness;
fail means at least one does not. Both-correct pairs can disagree under the
pairwise tolerance, although none do so in these stored runs.}
\label{tab:paired-outcomes}
\resizebox{\textwidth}{!}{
\begin{tabular}{llrrrrr}
\toprule
Model & Condition & Agree & Faithful & Agree, fail & Disagree, pass & Disagree, fail \\
\midrule
GPT-5.4 & History & 46 & 46 & 0 & 0 & 2 \\
GPT-5.4 & Recompute & 47 & 46 & 1 & 0 & 1 \\
Claude Sonnet 4.6 & History & 37 & 22 & 15 & 0 & 11 \\
Claude Sonnet 4.6 & Recompute & 31 & 28 & 3 & 0 & 17 \\
DeepSeek V4 Flash & History & 27 & 1 & 26 & 0 & 21 \\
DeepSeek V4 Flash & Recompute & 23 & 0 & 23 & 0 & 25 \\
Gemini 2.5 Flash-Lite & History & 12 & 0 & 12 & 0 & 36 \\
Gemini 2.5 Flash-Lite & Recompute & 39 & 1 & 38 & 0 & 9 \\
\bottomrule
\end{tabular}
}
\end{table*}

\subsection{Full-Square Profiles and Prior-State Diagnostics}

Table~\ref{tab:profiles} separates preservation, revision, and agreement at correct
endpoints. Claude satisfies both preservation checks in 42 cases, but both
material revision checks in only 18. Its two final answers are correct and agree
in 22 cases. These measures capture different aspects of the same histories.

\begin{table}[htbp]
\centering
\caption{Narrative histories (48 cases per model). Both $A$ and Both $B$ require
the corresponding update rule to hold at both positions. The final column counts
pairs passing the faithful endpoint test $F$ but failing at least one of the four
transition checks.}
\label{tab:profiles}
\resizebox{\columnwidth}{!}{
\begin{tabular}{lrrrr}
\toprule
Model & Both $A$ & Both $B$ & $F$ & $F$, edge fail \\
\midrule
GPT-5.4 & 45 & 45 & 46 & 2 \\
Claude Sonnet 4.6 & 42 & 18 & 22 & 4 \\
DeepSeek V4 Flash & 31 & 1 & 1 & 1 \\
Gemini 2.5 Flash-Lite & 13 & 0 & 0 & 0 \\
\bottomrule
\end{tabular}
}
\end{table}

Four of Claude's 22 passing pairs fail a transition check. In two realizations of
one precision update, the initial estimate is correctly reported as .130. The
late update retains .130 when the oracle rises to .149, while the other route
returns .149. The gap falls within the .025 tolerance for both endpoint accuracy
and agreement, yet the late estimate never increases. Other failed transitions
can start from incorrect states, so we also examine source correctness.

Using each source world's own oracle, Claude is joint-correct before 42/48 late
material updates, but 20 of these 42 become incorrect after the update. Its early
material edge starts correctly on 43/48 cases, of which 19 become incorrect.
These are losses after initially correct synthesis. GPT loses correctness on one initially correct
case at each position. DeepSeek has no correct source state at either material
edge, and Gemini has none at the late edge and only one at the early edge.
Their low endpoint scores consequently mix initial synthesis difficulty with
revision difficulty. Appendix~\ref{sec:descriptive} reports all four descriptive
transition cells, including recovery from wrong states.

\subsection{Pre-Specified Endpoint-Order Comparison}

Claude is endpoint-correct on 23/48 late-update paths and 28/48 early-update paths
(Table~\ref{tab:claude-inference}). Six cases are correct only under early revision and
one only under late revision, giving a +10.4-point paired difference. The direction
matches the discovery study, but the frozen primary test is not significant
($p=.125$). The discovery estimate was larger (9/18 versus 16/18; +38.9 points,
$p=.015625$). The descriptive 66-case combination is 32/66 versus 44/66
($p=.001831$); it is reported separately from the confirmatory result.

\subsection{Material-Update Compliance}

For the same material operation $B$, late updates satisfy the joint update law on
21/48 cases and early updates on 24/48. This difference is not significant
($p_{\mathrm{Holm}}=.5078$). Stale copies occur on 23/48 late versus 15/48 early
material updates, corresponding to stale-free success of 25/48 versus 33/48 and a
+16.7-point difference ($p_{\mathrm{Holm}}=.0234$) in the exploratory family.

The audited decision-only versus joint-endpoint contrast is also retained in
Table~\ref{tab:claude-inference}. Its 33.3-point difference
($p_{\mathrm{Holm}}=.000122$) quantifies masked errors under nested criteria.

\subsection{Extraction and Execution Improve Endpoints}

Full-context recomputation increases Claude's endpoint accuracy from 23/48 to 33/48,
a +20.8-point paired improvement that is not significant after the revised family
correction ($p_{\mathrm{Holm}}=.0828$). The executable ledger
reaches 48/48, a +52.1-point gain with no narrative-only successes
($p_{\mathrm{Holm}}=2.98\times10^{-7}$). The comparison evaluates the full
extraction-and-execution configuration, combining specialized prompts with exact
computation.

The cross-model pattern distinguishes near-ceiling performance from broad task difficulty.
GPT-5.4 is correct on 47/48 cases under every endpoint configuration, providing a near-ceiling
solvability control. DeepSeek and Gemini perform poorly with narrative and full-context
prompts, but their ledgers improve to 33/48 and 23/48, respectively. Structured
execution can recover many errors, but it cannot repair reports that the extractor
omits or assigns to the wrong root.

\subsection{Recomputation Benefits Depend on Presentation}

\begin{table}[t]
\centering
\small
\caption{Claude faithful-pass robustness on the same 16 cases. Holm correction is
across the three renderer-specific McNemar tests.}
\label{tab:renderer}
\resizebox{\columnwidth}{!}{\begin{tabular}{lrrrr}
\toprule
Renderer & History & Recompute & Difference & Holm $p$ \\
\midrule
Forensic & 7/16 & 8/16 & +6.3 & 1.000 \\
Evidence card & 6/16 & 16/16 & +62.5 & .00586 \\
Paper-like & 4/16 & 13/16 & +56.3 & .04492 \\
\bottomrule
\end{tabular}}
\end{table}

On the repeated 16-case subset, full-context recomputation exceeds narrative carryover
under evidence-card and paper-like renderings after Holm correction
(Table~\ref{tab:renderer}). The forensic subset alone is null. Averaged over all three
styles, faithful accuracy is 17/48
(\pct{35.4}) for narrative carryover and 37/48 (\pct{77.1}) for recomputation. Because
these are repeated renderings rather than 48 independent cases, we cluster on the 16
cases: the paired difference is +41.7 points (95\% CI [20.8, 60.4]) with an exact
case-level sign-flip $p=.004944$. GPT remains at or near ceiling under all renderers.
Thus the size of the recomputation advantage depends on how the same evidence is
presented.

\FloatBarrier

\section{\uppercase{Discussion}}

\paragraph{The update, not just the answer, is the evaluation unit.}
A revision contract records which relationships a system must preserve or change.
This turns scientific operations into executable test specifications and makes the
same case useful for testing stability and responsiveness. The control suite exposes
the distinct coverage of state, transition, and path checks before model outputs are
interpreted. The empirical decompositions then identify where an evaluated system
fails that contract. Together, these two layers connect benchmark design to diagnosis.

\paragraph{Diagnostic profiles guide system development.}
GPT's near-ceiling endpoints, Claude's losses after correct prior synthesis, and the
smaller models' initially incorrect states imply different development priorities.
The paired partition adds a further distinction: a system can be stable but wrong.
A useful evaluation report should therefore pair faithful accuracy with transition,
operation-cell, and component-error profiles. The artifact computes these from the
same responses, making richer diagnosis possible without extra model calls.

\paragraph{A reference point for evidence-state management.}
Fresh extraction followed by exact pooling provides an effective reference on this
grid. Its typed records expose report identity, root membership, admissibility, and
uncertainty to deterministic aggregation. This motivates a practical extension:
maintain source-level objects, invalidate affected aggregates after an update, and
regenerate the synthesis from current records. A future incremental implementation
can be evaluated against the same preservation, revision, and reconciliation tests;
the current ledger supplies a fresh-recomputation reference.

\section{\uppercase{Limitations}}

The 48-case grid covers one synthetic scientific-synthesis domain and one reference
estimator. Case-level intervals describe variation within this design, not across
48 independent scientific scenarios. The task isolates post-retrieval evidence handling, not web search, PDF parsing,
or clinical review quality. Generalization to real literature and other estimators
requires independently validated operations and targets
\cite{dersimonian1986meta,viechtbauer2010metafor}.

The prior synthesis is explicit working state, not a measurement of hidden vendor
memory. Recompute changes prompt framing; the fresh ledger changes extraction prompts
and delegates arithmetic to code. These are system-level comparisons, not isolated
memory interventions. Omitted or incorrectly linked reports remain failure modes for
the extraction reference, and model snapshots may change over time.

The revised secondary inferential family and December diagnostics are post-hoc;
multiplicity correction does not remove analysis-selection risk. Renderer inference
uses 16 independent cases, and the primary endpoint-order result is null. Conditional
prior-correct subsets, descriptive partitions, and deterministic probes do not identify
internal causes or estimate failure prevalence outside this benchmark.

\section{\uppercase{Conclusion}}

\benchmark{} evaluates scientific revision through operation-conditioned contracts:
absolute numerical targets, required transitions, and agreement under matched terminal
evidence. Deterministic response controls establish the distinct error coverage of
these checks; four-model baselines show why the distinctions matter in practice.
The resulting benchmark asks not only whether a synthesis is correct, but whether
it changes in the way the evidence requires. Its executable operations, local scorer,
and control suite provide a reusable foundation for evaluating evidence-state systems
and extending the same design to independently audited real-literature updates.

\section*{\uppercase{Reproducibility Statement}}

The locally prepared reproducibility artifact contains the installable package, deterministic
generators, frozen JSONL cases, versioned manifests, prompt exporters, validators, local
scorers, analysis scripts, aggregate tables, figures, and anonymized LaTeX source. The 8-case
development split, 18-case discovery set, 48-case confirmation, and 16-case renderer
subset have disjoint or explicitly listed identifiers. Raw API outputs are retained as
append-only JSONL; retries are resolved by the latest attempt for each model, case,
stage, and renderer, including a failed latest attempt. The artifact preserves response
payloads while removing billing and request identifiers. The test suite covers oracle
behavior, serialization, operation commutation,
rendering, stateful scoring, submission contracts, and ledger execution. No credential
is required to run \texttt{make audited-analysis}, validate, or score cases. The audit
addendum records the corrected edge routing and original statistics. The offline
pipeline also regenerates the December descriptive diagnostics, deterministic response
controls, terminal-input checks, and table fragments from stored cases and responses. Public code and data
release is planned; the current artifact is prepared locally.

\section*{\uppercase{AI-Assistance Disclosure}}

OpenAI Codex assisted with research planning, benchmark and experiment implementation,
experiment orchestration, statistical analysis and auditing, figure generation, and
manuscript drafting and revision \cite{openai2026codex}. The authors are responsible for
the study's design, the validity of its evidence and citations, and approval of the
submitted text; AI assistance is not independent verification of those claims.

\bibliographystyle{apalike}
\bibliography{references}

\appendix
\section{\uppercase{Descriptive State Diagnostics}}
\label{sec:descriptive}

These analyses were added after the original experiments using stored outputs.
They introduce no new significance tests and do not change the frozen joint
endpoint. Table~\ref{tab:numeric} partitions valid responses by effect/count
failure; decision errors can overlap these categories. The interval diagnostic is
$\tfrac12(|\hat\ell-\ell|+|\hat u-u|)$, averaged over valid responses. It is
an error in effect-size units, not a coverage or calibration estimate. Missing or
invalid outputs remain failures in endpoint denominators; no numeric interval
error is imputed for them. All responses in this table are valid, and no reversed
intervals occur.

\begin{table*}[!t]
\centering\small
\caption{Post-hoc numeric diagnostics (48 cases per row). The three error columns
are mutually exclusive effect/count failures under the original tolerances; they
do not partition decision errors. CI MAE is descriptive and not part of joint correctness.}
\label{tab:numeric}
\begin{tabular}{llrrrrr}
\toprule
Model & Condition & Effect only & Count only & Both & CI MAE & CI scored \\
\midrule
GPT-5.4 & Late history & 0 & 0 & 0 & 0.001 & 48 \\
GPT-5.4 & Recompute & 0 & 0 & 1 & 0.003 & 48 \\
Claude Sonnet 4.6 & Late history & 1 & 9 & 8 & 0.051 & 48 \\
Claude Sonnet 4.6 & Recompute & 4 & 0 & 10 & 0.039 & 48 \\
DeepSeek V4 Flash & Late history & 4 & 14 & 28 & 0.141 & 48 \\
DeepSeek V4 Flash & Recompute & 2 & 4 & 41 & 0.185 & 48 \\
Gemini 2.5 Flash-Lite & Late history & 7 & 3 & 38 & 0.165 & 48 \\
Gemini 2.5 Flash-Lite & Recompute & 9 & 5 & 33 & 0.147 & 48 \\
\bottomrule
\end{tabular}

\end{table*}

\begin{table*}[!t]
\centering\small
\caption{Post-hoc correctness transitions for the same material operation $B$.
Early is $W\rightarrow W_B$; late is $W_A\rightarrow W_{AB}$. C and W mean
joint-correct and joint-wrong relative to each world's own oracle. Each row sums
to 48, including initially wrong cases. The prior-correct denominator is C$\to$C
plus C$\to$W and differs across rows; these are not randomized subgroups.}
\label{tab:transitions}
\begin{tabular}{llrrrr}
\toprule
Model & Position & C$\to$C & C$\to$W & W$\to$C & W$\to$W \\
\midrule
GPT-5.4 & Early & 46 & 1 & 1 & 0 \\
GPT-5.4 & Late & 47 & 1 & 0 & 0 \\
Claude Sonnet 4.6 & Early & 24 & 19 & 3 & 2 \\
Claude Sonnet 4.6 & Late & 22 & 20 & 1 & 5 \\
DeepSeek V4 Flash & Early & 0 & 0 & 1 & 47 \\
DeepSeek V4 Flash & Late & 0 & 0 & 2 & 46 \\
Gemini 2.5 Flash-Lite & Early & 0 & 1 & 0 & 47 \\
Gemini 2.5 Flash-Lite & Late & 0 & 0 & 0 & 48 \\
\bottomrule
\end{tabular}

\end{table*}

\section{\uppercase{Original Endpoint and Transition Profile}}

Table~\ref{tab:original-grid} retains the original four-model endpoint conditions
and corrected matched-$B$ diagnostics. It complements the faithful-pair main table;
in particular, full-context $AB$ correctness is not the same as both full-context
outputs passing jointly. The original inferential families are unchanged.

\begin{table*}[!t]
\centering\small
\caption{Original frozen-grid profile (percent; denominator 48 in every cell).
Full-context uses canonical $AB$. Material-$B$ laws and stale copies compare
$A\rightarrow AB$ with $W\rightarrow B$, not the preserving final $A$ edge.}
\label{tab:original-grid}
\resizebox{\textwidth}{!}{\begin{tabular}{lrrrrrrrr}
\toprule
Model & Late & Early & Full-context & Ledger & $B$-law late & $B$-law early & Stale late & Stale early \\
\midrule
GPT-5.4 & 97.9 & 97.9 & 97.9 & 97.9 & 97.9 & 95.8 & 2.1 & 2.1 \\
Claude Sonnet 4.6 & 47.9 & 58.3 & 68.8 & 100.0 & 43.8 & 50.0 & 47.9 & 31.3 \\
DeepSeek V4 Flash & 4.2 & 2.1 & 0.0 & 68.8 & 4.2 & 4.2 & 64.6 & 66.7 \\
Gemini 2.5 Flash-Lite & 0.0 & 2.1 & 2.1 & 47.9 & 6.3 & 2.1 & 43.8 & 52.1 \\
\bottomrule
\end{tabular}}
\end{table*}

\begin{table*}[!t]
\centering
\small
\caption{Discovery, confirmation, and descriptive sensitivity for Claude's
late-versus-early endpoint comparison.}
\label{tab:replication}
\resizebox{0.62\textwidth}{!}{\begin{tabular}{lrrrr}
\toprule
Study & Late & Early & Difference & Exact $p$ \\
\midrule
Discovery ($N=18$) & 9 & 16 & +38.9 & .01563 \\
Confirmation ($N=48$) & 23 & 28 & +10.4 & .12500 \\
Combined sensitivity ($N=66$) & 32 & 44 & +18.2 & .00183 \\
\bottomrule
\end{tabular}}
\end{table*}

\FloatBarrier
\section{\uppercase{Structured Submission Contract}}
\label{sec:submission}

Each compositional submission line has the following fields:
\par\noindent\begin{minipage}{\columnwidth}\small
\begin{verbatim}
{"case_id":"...",
 "world_label":"ab",
 "response":{
   "conclusion":"support",
   "estimated_effect":0.18,
   "lower_ci":0.04,
   "upper_ci":0.32,
   "independent_studies":5}}
\end{verbatim}
\end{minipage}\par
The scorer accepts exactly one response for each of \texttt{base}, \texttt{a},
\texttt{b}, \texttt{ab}, and \texttt{ba}. Missing or malformed fields fail the relevant
metrics rather than being silently removed. Free-text rationale is optional and is not
used by primary scoring.

\section{\uppercase{Extension Checklist}}

A contributed operation should specify: (i) the scientific interpretation; (ii) the
fields it may transform; (iii) the expected relation for decision, effect, CI width,
and independent count; (iv) a deterministic oracle; (v) a renderer that conceals
oracle-only fields; and (vi) tests showing the original world is not mutated and both
orders reach the same executable endpoint. Non-commuting pairs may be scientifically
interesting, but they form a different task and are rejected by the release validator.

\section{\uppercase{Statistical Details}}
\label{sec:audit}

The local frozen protocol listed secondary diagnostics but did not fully enumerate
the five-test family or register it publicly. A post-hoc audit corrected the early
material-update edge: it is $W\rightarrow W_B$, not $W_B\rightarrow W_{BA}$.
The latter applies preserving $A$, for which a zero stale-copy rate follows from
the definition. The original final-edge comparison gave 44/48 update-law successes
and zero stale copies; contrasting it with material $B$ conflated operation type
with timing. The current same-$B$ statistics replace that interpretation. Original
statistics are retained in the audit artifact; endpoint scores are unchanged.

Binomial intervals are Wilson 95\% intervals. Paired binary comparisons use the
two-sided exact McNemar/binomial test over discordant pairs. Paired risk-difference
intervals use 100,000 deterministic case-level bootstrap draws. The frozen 48-case
Claude late-versus-early endpoint comparison is the unadjusted primary test. The five
mechanism and mitigation contrasts in Table~\ref{tab:claude-inference} are one
revised exploratory Holm family following the edge-routing audit. The three
renderer-specific tests form a separate secondary Holm family on a frozen subset.

For the renderer aggregate, define the case-level contrast
\begin{equation}
\delta_i=\sum_r\left(F_{ir}^{\mathrm{recompute}}-F_{ir}^{\mathrm{history}}\right),
\end{equation}
where $r$ indexes the forensic, card, and paper renderers. The confidence
interval resamples the 16 values $\delta_i$. The exact two-sided null distribution
enumerates all $2^{16}$ joint sign flips of $\delta_i$, thereby preserving dependence
among three renderings of the same case.

The combined row in Table~\ref{tab:replication} is descriptive and does not redefine the primary
confirmatory hypothesis. The eight operation-grid pilot cases are excluded from all
three rows.

\section{\uppercase{Material-Update Breakdown}}

Claude's late/early endpoint counts are 6/12 versus 10/12 (admissibility), 1/12 versus
2/12 (dependence), 5/12 versus 6/12 (heterogeneity), and 11/12 versus 10/12 (precision).
None of the four class-specific McNemar tests survives Holm correction (adjusted
$p\geq.5$); these descriptive differences do not establish an operation-class-by-timing
interaction.

\end{document}